\pdfoutput=1
\documentclass[sigconf,urlbreakonhyphens=false]{acmart}
\renewcommand\footnotetextcopyrightpermission[1]{}
\usepackage{booktabs}
\usepackage{xcolor}
\usepackage{pifont}
\usepackage{algorithm}
\usepackage{algpseudocode}
\usepackage{enumitem}
\newcommand{\name}{\textsc{Cert\-Mem}}
\newcommand{\tabstyle}{\footnotesize\setlength{\tabcolsep}{2pt}\renewcommand{\arraystretch}{1.0}}
\newcommand{\cone}{\ding{182}}\newcommand{\ctwo}{\ding{183}}\newcommand{\cthree}{\ding{184}}\newcommand{\cfour}{\ding{185}}
\newcommand{\M}{\mathcal{M}}
\newcommand{\B}{\mathcal{B}}
\newcommand{\Rep}{\mathsf{Rep}}

\newcommand{\poss}{\mathsf{poss}}
\newcommand{\val}{\mathrm{val}}
\newcommand{\none}{\mathsf{none}}
\newcommand{\maxs}{\max\nolimits_{\succ}}
\newcommand{\undet}{\textsf{undetermined}}

\begin{document}
\title[\name: Reliable Long-Term Memory via Certain Answers]{\name: Towards Reliable Long-Term Memory for LLM Agents via Certain Answers}

\author{Enhao Huang}
\authornote{Both authors contributed equally to this research.}
\affiliation{\institution{Zhejiang University}\city{Hangzhou}\country{China}}
\email{huangenhao@zju.edu.cn}

\author{Kaichun Hu}
\authornotemark[\value{footnote}]%
\affiliation{\institution{Zhejiang University}\city{Hangzhou}\country{China}}
\email{tauhkc@zju.edu.cn}

\author{Yiming Li}
\authornote{Corresponding author.}
\affiliation{\institution{Nanyang Technological University}\country{Singapore}}
\email{liyiming.tech@gmail.com}

\author{Mengze Hong}
\affiliation{\institution{Hong Kong Polytechnic University}\city{Hong Kong}\country{China}}
\email{mengze.hong@connect.polyu.hk}

\author{Di Jiang}
\affiliation{\institution{Hong Kong Polytechnic University}\city{Hong Kong}\country{China}}
\email{di-prof.jiang@polyu.edu.hk}

\author{Wangze Ni}
\affiliation{\institution{Zhejiang University}\city{Hangzhou}\country{China}}
\email{niwangze@zju.edu.cn}

\author{Zhan Qin}
\affiliation{\institution{Zhejiang University}\city{Hangzhou}\country{China}}
\email{qinzhan@zju.edu.cn}

\author{Kui Ren}
\affiliation{\institution{Zhejiang University}\city{Hangzhou}\country{China}}
\email{kuiren@zju.edu.cn}

\renewcommand{\shortauthors}{Huang et al.}

\begin{abstract}
Long-term memory has emerged as a critical component of LLM agents that work with users and with each other over
weeks of interaction. However, existing agent memories rely on an implicit assumption that every conflict among
remembered facts has a single winner: they let the model pick one version, overwrite older entries with newer ones, or
resolve conflicts at read time into one value. We show that this assumption breaks whenever the evidence only
partially orders the versions (a fact recorded late, an unverified report, an undated statement) or when a fact depends
on another that has since changed; the memory then returns a confident but unsupported answer. To address this issue,
we propose \name, a memory that answers with \emph{certain answers}, a notion from the theory of inconsistent
databases. Specifically, \name{} stores what an LLM extracts from each session as versions under key constraints,
dependency rules and deletions, orders them by a partial priority derived from source and valid time, and returns a
value only if it holds in every preferred repair of the memory; otherwise it reports that the answer is not determined
and why. Certain answers over this memory are sound, independent of the order in which facts are written, and
computable in polynomial time for rooted path queries. Extensive experiments on three benchmarks, two agent harnesses
and three LLM backbones show that \name{} cuts wrong answers by a wide margin under dependency changes, deletions and
partially ordered evidence, matches the strongest baselines on standard conflicts, and reads several times fewer tokens per question than full-context reading.
Code and data are available at \url{https://github.com/EonHao/CertMem}.
\end{abstract}

\begin{teaserfigure}
  \centering
  \includegraphics[width=\textwidth]{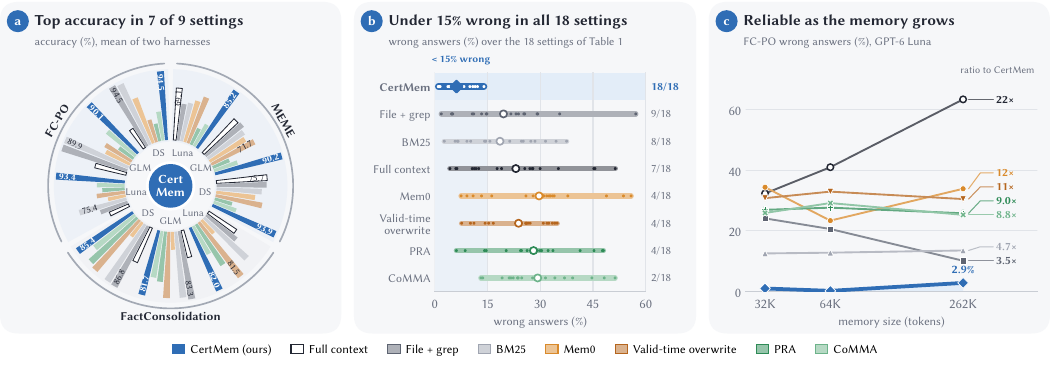}
  \caption{(a)~\name{} is the most accurate method, or tied, in seven of nine settings and within 1.7 points in the other
  two (sector-wise truncated scales). (b)~It is the only method under 15\% wrong answers in all 18 settings of
  Table~\ref{tab:main}. (c)~On FC-PO its wrong-answer rate stays below 3\% up to 262K tokens, 3.5--22$\times$ below every baseline.}
  \label{fig:teaser}
\end{teaserfigure}

\edef\SavedExHyphenPenalty{\the\exhyphenpenalty}\exhyphenpenalty=10000
\maketitle
\exhyphenpenalty=\SavedExHyphenPenalty\relax
\pagestyle{plain}

\section{Introduction}

The rapid evolution of large language models (LLMs) has catalyzed a shift from single-turn assistants to
\emph{agents} that act on a user's behalf over weeks of interaction. Unlike a stateless chatbot, such an agent is
distinguished by a \emph{long-term memory}: it records what it learns about the user, the user's projects and the
world (e.g., the medication a user takes, the release process of a team, where a colleague now lives), and it consults
this memory before it acts. Memory files and memory tools now ship with widely used coding agents and personal
assistants, and multi-agent systems increasingly share one memory among several
agents~\cite{packer2023memgpt,chhikara2025mem0,rasmussen2025zep,zhang2024memorysurvey}. These properties allow agents to
personalize, to resume long tasks, and to coordinate, which makes the correctness of what memory returns a first-class
concern: agents act on what their memory returns.

However, a long-lived memory inevitably holds \emph{conflicting versions} of the same fact, and the evidence that
orders them is often incomplete. \cone~Temporal databases have long separated the time at which a fact holds, its
\emph{valid time}, from the time at which it is recorded~\cite{snodgrass1985taxonomy}. In agent memory the two routinely
diverge: a forwarded e-mail arrives today but reports an address that held last year, a report comes from a source less
reliable than the user's own statements~\cite{dong2009source}, and a statement carries no date at all, so the evidence orders the versions only
partially. \ctwo~Facts also depend on each other. Truth maintenance systems~\cite{doyle1979tms} and belief
revision~\cite{alchourron1985agm} hold that a belief must be withdrawn once the reasons that support it are gone: a
user's medication is determined by a health condition, so once the condition changes, the old medication is no longer
supported, even though nothing has explicitly replaced it. In both cases the evidence does not single out one version,
and the correct behavior is to say so. This is exactly the setting studied by
the theory of \emph{inconsistent databases}, where a database violates its integrity constraints and a query is
answered by \emph{consistent query answering}: an answer is returned only if it holds in every \emph{repair}, i.e., every
consistent database that the evidence permits~\cite{arenas1999cqa,bertossi2011book,staworko2012prioritized}.

Existing agent memories mainly handle conflicts in three ways. (1)~\emph{Reading the raw text}: the whole history is
placed in the agent's context, or passages are retrieved with a search tool or BM25~\cite{hu2025mab,robertson2009bm25},
and the LLM resolves conflicts while it reads. The resolution is implicit and unstable, since LLMs weigh conflicting
passages inconsistently~\cite{xu2024conflicts} and overlook evidence in the middle of long
contexts~\cite{liu2024lost}. (2)~\emph{Write-time consolidation}: when a fact arrives, the memory decides at once how
it relates to the stored ones. Mem0 lets an LLM add, update or delete an entry~\cite{chhikara2025mem0}, MemGPT lets the
agent edit its own memory~\cite{packer2023memgpt}, A-Mem rewrites related notes~\cite{xu2025amem}, and Zep invalidates
an edge of its temporal knowledge graph once a newer one contradicts it~\cite{rasmussen2025zep}. Each decision commits
to one version before later evidence arrives, and discarded versions are never weighed again. (3)~\emph{Read-time
resolution}: the memory keeps every version and resolves conflicts when a question comes. Structured post-retrieval
assembly keeps the newest version of each retrieved fact~\cite{reddy2026car}, and CoMMA groups provenance-aware claims
into conflict clusters and resolves each by heuristics or an LLM, which may also qualify, clarify or
abstain~\cite{wang2026comma}. Despite their effectiveness on standard benchmarks, these approaches share a
fundamental weakness: they implicitly assume that every conflict has a single winner under a total order (by
arrival, by valid time, or by the model's judgment), and those that may abstain leave that decision to the same
judgment rather than derive it from the evidence, although LLMs are known to answer confidently when they should
abstain~\cite{kadavath2022know,wen2025abstention}. This setting is idealized: in real memories, versions are only
partially ordered and facts depend on each other. When the assumption fails, they return one version as if it were
established, and the error is silent: the agent acts on it confidently.

We argue that this failure is fundamental rather than a matter of better prompts or larger models: a method that must
output one value cannot express that the evidence does not determine it. Consistent query answering offers the missing
principle, since it separates what the evidence \emph{entails} from what it merely \emph{permits}, and decades of work have charted when this
separation can be computed efficiently~\cite{koutris2021path,koutris2024rooted}. Since existing memories lack this separation, a
critical question arises: \emph{can an agent's memory return only what its evidence determines, and say
so when it does not?}

The answer is positive. In this paper, we propose \name, a memory for LLM agents that answers with certain answers.
Our key insight is that the LLM is needed only at the boundary with natural language, to turn sessions into facts and
questions into queries, whereas the decision of what the memory knows is a database problem with a precise answer.
Specifically, \name{} operates in three stages. It first reads each session with an LLM and records facts, dependency
rules and deletion requests, taking valid time and source from the session itself. It then stores them as versions
under key constraints, ordered by a partial priority (a more trusted source wins; at equal trust, a later valid time
wins; undated versions stay incomparable), with each dependency rule deriving a new version of its dependent fact when
its source changes. Finally, it answers a question by evaluating the query in every preferred
repair~\cite{staworko2012prioritized} and returning a value only if all repairs agree; otherwise it reports that the
answer is not determined, with the reason. We show that these answers are sound, that they do not depend on the order
in which facts are written (so agents sharing one memory reach the same answers), and that they are computable in
polynomial time for the rooted path queries that agents ask. \name{} is exposed as a tool, so any agent harness can use
it.

We conduct an extensive evaluation covering three LLM backbones (GPT-6 Luna~\cite{openai2026gpt6}, GLM-5.3
Flash~\cite{zai2026glm53} and DeepSeek V4.1 Flash~\cite{deepseek2026v41}), two agent harnesses (the widely used opencode and the
minimal mini-swe-agent), three benchmarks (MEME~\cite{jung2026meme}, FactConsolidation~\cite{hu2025mab}, and its partially ordered variant FC-PO that we construct), and seven baselines that
cover all three categories above. \name{} is the only method that answers over 80\% of the questions correctly with under 15\% wrong answers in all 18 settings (overview in Figure~\ref{fig:teaser}). On MEME, \name{} answers 84.3--94.7\% of the questions correctly with 4.1--6.8\% wrong answers,
whereas the baselines give wrong answers on 19.0--51.3\% of the questions, mostly repeating values that a dependency
change or a deletion invalidated. On standard conflicts, \name{} is on par with the strongest baselines, and
reads 2--46$\times$ fewer tokens per question than full-context reading. On FC-PO with GPT-6 Luna, \name{} stays below 3\% wrong answers
from 32K to 262K tokens, while full-context reading climbs from 32\% to 63\%.

Our main contributions are four-fold: \cone~We reveal that existing agent memories rest on a single-winner assumption
and show that it fails silently under partially ordered evidence, dependency changes and deletions. \ctwo~We
formulate agent memory as consistent query answering over prioritized repairs with keys, dependency rules and
deletions, and show that certain answers are sound, order-independent and tractable for rooted path queries. \cthree~We
propose \name, a simple yet effective memory that confines the LLM to extraction and query translation and plugs into
agent harnesses as a tool. \cfour~We release FC-PO and conduct extensive experiments across benchmarks, harnesses and
backbones, which verify that \name{} gives far fewer wrong answers at a fraction of the reading cost.

\begin{figure}[t]
  \centering
  \includegraphics[width=\columnwidth]{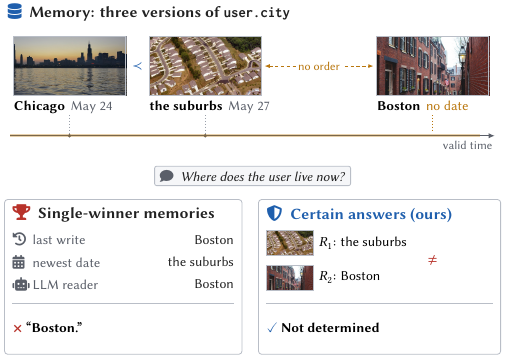}
  \caption{Three versions of the user's city; the undated one (amber) could fall anywhere on the time line.
  Single-winner memories pick one version and state it as fact. Certain answers keep every version that no other
  version outranks; since the two preferred repairs disagree, the answer is reported as not determined. Photos: CC0
  and public domain.}
  \label{fig:insight}
\end{figure}

\section{Background and Related Work}

\subsection{Long-Term Memory for LLM Agents}
Memory lets an agent carry information across sessions beyond its context window. Existing designs can be broadly
categorized into raw-text memories and structured memories. Raw-text memories keep the history and retrieve from it:
MemGPT pages text between a working context and an archive~\cite{packer2023memgpt}, generative agents score
memories by recency, importance and relevance~\cite{park2023generative}, and retrieval-augmented
generation~\cite{lewis2020rag} with BM25 or graph indexes~\cite{gutierrez2024hipporag} serves as a strong default; coding
agents keep memory files and search them. Structured memories extract facts and maintain them: Mem0 decides
for each new fact whether to add, update or delete an existing one~\cite{chhikara2025mem0}, A-MEM links notes into an
evolving network~\cite{xu2025amem}, and Zep stores a temporal knowledge graph in which a new edge invalidates the
edges it contradicts~\cite{rasmussen2025zep}. Benchmarks probe recall over long conversations~\cite{maharana2024locomo},
knowledge updates and abstention~\cite{wu2025longmemeval}, conflict resolution~\cite{hu2025mab}, and dependencies and
deletion~\cite{jung2026meme}. Yet existing memories return a single value and
resolve every conflict by recency or by the model's judgment; neither can state that the evidence
leaves the answer open, let alone explain why.

\subsection{Conflicts and Uncertainty in Agent Memory}
Knowledge conflicts between a model's parameters and its context, and among context passages, are well
documented~\cite{xu2024conflicts}, and LLMs are known to answer confidently when they should
abstain~\cite{kadavath2022know,wen2025abstention}. For memory, FactConsolidation turns counterfactual edits from
MQuAKE~\cite{zhong2023mquake} into numbered fact streams in which the newer fact holds~\cite{hu2025mab}; all methods
evaluated there stay below 28\% on its multi-hop questions. Two recent methods target this setting directly: structured post-retrieval assembly (PRA) keeps
the newest version of each fact and resolves multi-hop questions hop by hop~\cite{reddy2026car}, and CoMMA extracts
provenance-aware claims and resolves each conflict cluster by heuristics or an LLM, choosing among direct, qualified,
clarifying and abstaining answers~\cite{wang2026comma}. Outside agent memory, data fusion resolves conflicts among
sources by estimating how accurate each source is and keeping the most probable value~\cite{dong2009source}, and
truth maintenance systems record why each belief is held and retract it once its justification is gone~\cite{doyle1979tms},
as belief revision prescribes~\cite{alchourron1985agm}; neither, however, reports when the evidence leaves a value open.
What these methods share is that conflicts are resolved toward
a single winner under a total order. Two limitations follow. First, when two versions cannot be ordered, the method
still chooses, and the choice is reported as fact. Second, and more fundamentally, abstention is left to the model's
judgment rather than derived from the evidence, so it is not guaranteed when needed, and an abstention that does occur
does not state which versions conflict or which dependency has changed.

\subsection{Inconsistent Databases and Certain Answers}
A database that violates its integrity constraints can be queried through its \emph{repairs}, the maximal consistent
subsets of the data; an answer is \emph{consistent} (or certain) if it holds in every
repair~\cite{arenas1999cqa,bertossi2011book}, an idea that goes back to certain answers over incomplete
information~\cite{imielinski1984incomplete,libkin2014incomplete}. Under primary keys, the complexity of consistent query
answering has been charted for self-join-free conjunctive queries~\cite{fuxman2007rewriting,koutris2017cqa} and for
path queries~\cite{koutris2021path}. When some facts are preferred to others, prioritized repairs keep only the repairs
that cannot be improved under the priority~\cite{staworko2012prioritized}, whose complexity and ambiguity have been
studied in depth~\cite{fagin2015dichotomies,kimelfeld2017ambiguity}. These works assume a database whose facts are
given. In contrast, agent memory is written by an LLM from free text, its priority comes from time and source rather
than from a given relation, and its questions arrive in natural language. \name{} brings prioritized consistent query
answering to this setting and adds the dependency rules and deletions that agent memory needs, served to agents as one tool.

\section{Problem Formulation}\label{sec:problem}

\textbf{Memory.} An agent's memory is written from a stream of sessions. Each session contributes \emph{facts} $f =
(s, a, v)$, stating that subject $s$ (the user, a person, a project) has value $\val(f) = v$ for attribute $a$. Every fact carries
metadata from the channel it arrived through, not from the model: a valid time $\tau(f) \in \mathbb{T} \cup \{\bot\}$
($\bot$ when undated), a source trust level $\rho(f) \in \mathbb{N}$, and an arrival position $\pi(f)$. The
\emph{versions relation} $\M$ is the set of all recorded facts. An attribute is either single-valued or multi-valued;
for a single-valued attribute $a$, the pair $(s, a)$ is a \emph{key}, and its \emph{block} $\B_{s,a} = \{f \in \M :
f = (s, a, \cdot)\}$ may hold several conflicting versions from different sessions.

\textbf{Priority.} Versions in a block are ordered by a priority $\succ$:
\begin{equation}\label{eq:priority}
\begin{aligned}
f \succ g \iff{} & \rho(f) > \rho(g)\\
\lor{} & \big(\rho(f) = \rho(g) \land \tau(f), \tau(g) \neq \bot \land \tau(f) > \tau(g)\big).
\end{aligned}
\end{equation}
In general, a more trusted source wins, and at equal trust a later valid time wins. Trust is a verification
level set by the channel, so a newer unverified report does not revise a verified record. Section~\ref{sec:theory}
holds for any strict partial order; where recency should compete with trust, a more trusted version can outrank only
versions that are not newer, and a later, less trusted report then leaves the key undetermined. The relation is a strict partial
order; two versions from equally trusted sources are \emph{incomparable} when either is undated or their times tie.
Arrival order $\pi$ plays no role, which separates valid time from the time a fact was written.

\textbf{Dependency rules and deletion.} A rule $r = (\B_{s,a} \Leftarrow \B_{s',a'};\, c,\, w)$ states that the value
of key $(s,a)$ is determined by key $(s',a')$: versions of $(s,a)$ stated while $(s',a')$ had value $c$ remain supported
only while it keeps that value, and once it changes, $(s,a)$ takes the replacement value $w$, or no known value when
$w$ is not given (e.g., ``my medication is Quelmithin, determined by my lactose intolerance; if my health condition
changes, I will switch to a multivitamin''). We require the rule graph over keys to be acyclic. A deletion request for
$(s,a)$ adds a \emph{tombstone} version with value $\dagger$ and the request's valid time; it competes under $\succ$
like any other version. Keys are the special case without rules and tombstones, as in classical consistent query answering.

\textbf{Repairs and certain answers.} A \emph{preferred repair} $R$ chooses, for every key, one version that no other
version of the same block outranks, and keeps all versions of multi-valued attributes. Rules are applied in the
topological order of the rule graph: if the version chosen for a source $(s',a')$ differs from the condition $c$ of a
rule (a source holding $\bot_v$ differs from every $c$), the rule adds a \emph{derived} version of the dependent key,
with value $w$ (or the marker $\bot_v$ for an unknown value) and the source's valid time, before the dependent block is
repaired. A rule may also depend on a multi-valued attribute, which every repair keeps whole; it then fires in every
repair once a value other than $c$ is stated after the rule. Let $\Rep(\M)$ be the set of all preferred repairs. Questions are translated into \emph{rooted path queries}
$q = (s_0; a_1, \dots, a_k)$, which start at a named subject and follow attributes, the value of each step being the
subject of the next; $q(R)$ is the value it reaches in $R$, or $\none$.

\begin{definition}[Certain answer]\label{def:certain}
A value $v$ is the \emph{certain answer} to $q$ over $\M$ if $q(R) = v$ for every $R \in \Rep(\M)$; if no such value exists, the answer is
\emph{\undet}. A memory policy $P$ that returns an answer $P(q, \M)$ or abstains is \emph{sound} if every value it
returns is the certain answer, and \emph{maximal} if it returns a value whenever a certain answer exists, i.e., it never abstains needlessly.
\end{definition}

Soundness is the property that an agent needs: a sound memory never asserts a value that some history consistent with
the evidence refutes. Every single-winner policy, such as newest-by-arrival, newest-by-valid-time or an LLM's choice,
picks one repair and answers from it, and is therefore unsound as soon as $\Rep(\M)$ contains two repairs that disagree
(Figure~\ref{fig:insight}). The task is thus to build a memory that is sound and maximal, from facts that an LLM
extracts from free text, at a cost that scales gracefully.

\section{Method}\label{sec:method}

\begin{figure*}[t]
  \centering
  \includegraphics[width=\textwidth]{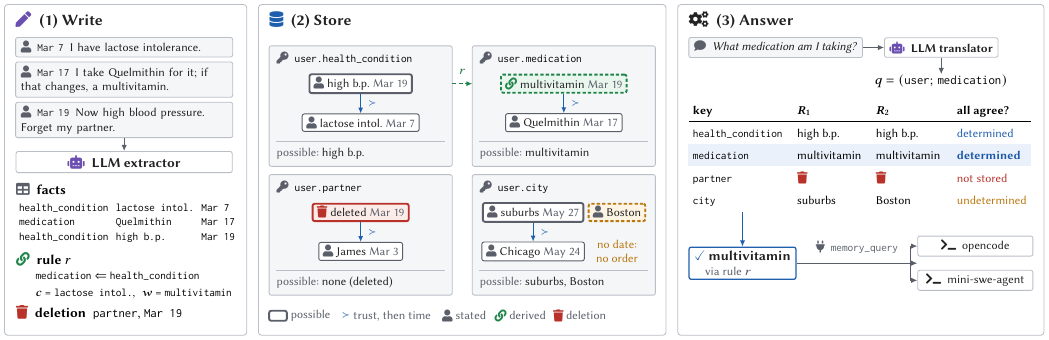}
  \caption{The components of \name{} on a running example. \ding{182}~An LLM records facts, a dependency rule and a
  deletion; valid time and trust come from the channel. \ding{183}~The store keeps one block of versions per key,
  ordered by the partial priority (higher versions above; a thick border marks a possible value): the rule adds a
  derived version, the deletion is a tombstone, and an undated version is incomparable. \ding{184}~A question becomes
  a rooted path query; preferred repairs choose one possible value per block, and a value is returned only if every
  repair agrees. The result is served to both agent harnesses through one tool.}
  \label{fig:method}
\end{figure*}

\subsection{Overview of \name}
As shown in Figure~\ref{fig:method}, \name{} places the LLM only where natural language enters or leaves the memory
and decides everything else with a deterministic engine. \name{} turns every session into facts, rules and deletions (Stage~1), keeps them
as a versions relation under keys and a partial priority (Stage~2), and answers each question with its certain answer
through an agent tool (Stage~3).

\subsection{Stage 1: Writing Facts, Rules and Deletions}
\name{} reads one session per LLM call. The prompt contains the session with numbered user turns, the current attribute
catalog, the known subjects, and the latest stored value of every key. The model returns (1) facts $(s, a, v)$ that the
user states as currently true, (2) dependency rules with their condition and, if stated, their replacement value, and
(3) deletion requests; it may add attributes to the catalog, each marked single- or multi-valued. Two choices make this
step reliable. First, valid time and trust come from the input, never from the model. Stage~1 records only what the
user states as currently true, so the time of the stating turn is a time at which the fact holds, and the latest
statement wins even when a change is reported weeks late; dated records (tool outputs, forwarded messages, reports of
other agents) keep their own date and source label. Second, showing the current memory lets the model file
an update under the attribute it updates (e.g., a new diagnosis under \texttt{health\_condition} rather than under a
new attribute), which is what keys and rules need in order to see a conflict.

\subsection{Stage 2: The Certain-Answer Engine}
\textbf{Possible values.} For a block $\B$, the \emph{possible values} $\poss(\B)$ are the values that some preferred
repair keeps. Under keys and $\succ$, a value is possible exactly when some version asserting it is not outranked by a
version asserting a different value (Proposition~\ref{prop:poss}); for multi-valued attributes, all values are kept.
\name{} computes $\poss$ in one pass over the block, without enumerating any repair.

\textbf{Rules and deletions.} Blocks with rules are evaluated in the topological order of the rule graph. For each
version $x$ that some repair chooses for a rule's source, the engine adds the derived version that $x$ implies (none if
$x$ matches the condition; the replacement value or $\bot_v$ otherwise). Each such branch is repaired on its own, and
the dependent block's possible values are the union over the branches; the priority is never applied across branches,
and a branch in which the block has no version leaves the block without a value in some repair. A tombstone that
survives makes the key report that the user removed the value; $\bot_v$ makes it report that a dependency changed
without a declared replacement.
\textbf{Query evaluation.} A rooted path query is evaluated by a set-valued walk: from the start subject, each step
replaces the current set of values with the possible values of the next attribute for each of them, keeping one choice
per key along a walk so that a path that revisits a key stays consistent. The answer is certain iff the walk ends in
exactly one value and no branch dies (finds no stored value); otherwise it is \undet. Algorithm~\ref{alg:certain} in Appendix~\ref{app:proofs} gives the engine; a rule whose source is multi-valued contributes a single option, since every repair keeps that source whole. For a multi-valued attribute, the
answer is the set of values that every repair keeps.

\textbf{Topic questions.} A question about a topic (``tell me everything about our on-call setup'') asks for every
certain fact about its subject. \name{} returns the certain values of the attributes that the translator selected,
followed by every other key of the same subject with a certain value, so that an attribute the translator missed is
still reported. When a selected attribute was deleted or is undetermined, that verdict alone is returned, so that no
other fact is read as its replacement. Questions about the history of a key (``list all vehicles I have had'') return
its versions in valid-time order, which is certain whenever that order is total among the versions.

\textbf{Robust translation.} Because the question is translated by an LLM, \name{} makes the translation robust in two
ways. A step may list several synonymous attributes from the catalog, which are pooled into one block and repaired
branch by branch like any block; pooling can only add conflicts. When a planned step finds no fact, the walk may insert
one bridging attribute or substitute the planned one, once per step, and follows every admissible reading; the answer
is returned only if all readings agree. Each device adds readings that must agree, withholds an answer, or lists values
that are themselves certain, so the tool asserts a value only if it is certain under every admissible reading.

\subsection{Stage 3: Certain Answers as an Agent Tool}
\name{} serves one tool, \texttt{memory\_query(question)}, which returns one of four outcomes: \emph{determined}, with
the value and its basis (the stating turn, or the rule that derived it); \emph{undetermined}, with the reason (e.g.,
two versions cannot be ordered, or a dependency changed); \emph{not stored}, when the user asked to delete the value;
and \emph{not found}, when the memory holds no value. An undetermined answer states the reason but not the candidate values, since a list of candidates invites the
agent to pick one. The tool plugs into opencode through the Model
Context Protocol~\cite{anthropic2024mcp} and into mini-swe-agent as a shell command, outside the agent's sandbox (Appendix~\ref{app:setup}). Because the agent reads a short answer instead of the history,
the tokens per question do not grow with the memory.

\subsection{Theoretical Analysis}\label{sec:theory}
We state the properties that make \name's answers trustworthy for an agent; full proofs are in Appendix~\ref{app:proofs}.

\begin{proposition}[Possible values]\label{prop:poss}
Under keys and the priority~\eqref{eq:priority}, preferred repairs choose, independently for every block, one version
that no version of the block outranks. Hence $v \in \poss(\B)$ iff some $f \in \B$ with value $v$ is outranked by
no $g \in \B$ of another value.
\end{proposition}

\begin{theorem}[Soundness and maximality]\label{thm:sound}
For rooted path queries over keys and deletions, the engine of \name{} (without query relaxation) is sound and maximal.
With acyclic dependency rules it is sound; it is also maximal when every key has at most one rule source and no two
distinct blocks read by the path share an ancestor in the rule graph (a key counting as its own ancestor), which in particular covers
all single-step questions.
\end{theorem}

Topic answers preserve both properties, since every value they list is itself the certain answer to the
single-step query on its key, as shown in Appendix~\ref{app:proofs}; they never assert an uncertain value.

\begin{proposition}[Order independence]\label{prop:order}
Given the extracted facts and rules, the answer of \name{} to any query depends only on $\M$ and $\succ$, not on the
order in which the facts were written.
\end{proposition}

\begin{theorem}[Tractability]\label{thm:ptime}
Under keys, deletions and rules in which every key has at most one source, the certain answer to a fixed rooted path
query is computable in time polynomial in $|\M|$.
\end{theorem}

In particular, Proposition~\ref{prop:order} matters when several agents write to one memory: given the facts they
extract, whoever writes first, every agent obtains the same answers, which no overwrite policy can guarantee. The
engine walks possible values key by key, which is exact under the condition of Theorem~\ref{thm:sound}; the proof of
Theorem~\ref{thm:ptime} decides the remaining cases exactly by checking which walks a repair realizes. A randomized check against an explicit enumeration of preferred repairs confirms both (Appendix~\ref{app:proofs}).
Theorem~\ref{thm:ptime} matters because consistent query answering under primary keys can be coNP-complete both for
path queries without a fixed start~\cite{koutris2021path} and for rooted tree queries~\cite{koutris2024rooted}; agent
questions are rooted paths, for which every repair determines a single walk from the named subject, and this keeps
the problem tractable.

\section{Experiments}\label{sec:exp}

\subsection{Experimental Setup}

\textbf{Benchmarks.} We use three benchmarks: one of conversations and two of synthetic fact streams.
(1)~\emph{MEME}~\cite{jung2026meme} (v1.1, filler32k, 100 episodes, 1,168 questions) tests recall, aggregation and tracking
together with three evolving tasks: \emph{cascade} (a dependency rule implies a new value), \emph{absence} (a dependency
changed and no new value was declared, so the answer is uncertain) and \emph{deletion}; each episode is queried before
and after a change event, and cascade, absence and deletion count only if the matching before-change question is also
answered correctly, as in the official protocol. (2)~\emph{FactConsolidation}~\cite{hu2025mab} (FC) at 32K, 64K and
262K tokens, with 100 single-hop and 100 multi-hop questions per size; conflicts are totally ordered by serial number.
(3)~\emph{FC-PO}, which we construct from the same contexts: in each block of the stream, 15\% of the conflicts become a
late restatement of an old value, 15\% an unverified newer report, and 15\% a newest fact without a date; each line
prints its valid time and source, which every method reads, and the generator labels a question \undet{} when the evidence does not determine it
(586 questions over the three sizes; Appendix~\ref{app:data}).

\textbf{Agents and models.} Every memory is used by an agent inside two harnesses: opencode~\cite{opencode2025}, a widely
used open-source coding agent, and mini-swe-agent~\cite{minisweagent2025}, a minimal bash-only agent. Both harnesses are
capped at 30 agent steps and 15 minutes per session, and every session is sandboxed. We use
three backbones, GPT-6 Luna~\cite{openai2026gpt6}, GLM-5.3 Flash~\cite{zai2026glm53} and DeepSeek V4.1
Flash~\cite{deepseek2026v41}, with the decoding settings of
their model cards; every component of a method (the agent, extraction, query translation, and the internal model of
Mem0, PRA and CoMMA) uses the same backbone.

\textbf{Baselines.} We compare \name{} with seven memories: (1) two harness-native memories: the full
history in the agent's context, following the long-context protocol of MemoryAgentBench~\cite{hu2025mab}, and a memory
file searched with the harness's own tools; (2) raw-text retrieval with BM25~\cite{robertson2009bm25}; (3) two
write-time consolidations: Mem0~\cite{chhikara2025mem0} and valid-time overwrite, the invalidation rule of
Zep~\cite{rasmussen2025zep} implemented on \name's own extracted facts so that only the semantics differ; and (4) two
read-time resolutions: structured post-retrieval assembly (PRA)~\cite{reddy2026car}, run with the authors' prompts and
code (their ``CAR v2''), and CoMMA~\cite{wang2026comma} reproduced from
the prompts in its appendix. Every memory is given to the agent as one tool with the same instructions.

\textbf{Evaluation metrics.} \emph{Accuracy} counts a question as correct when the agent gives the right value, or
abstains on a question whose answer the evidence does not determine. The \emph{wrong-answer rate} counts answers that
assert a wrong value, including a value given where the gold answer is undetermined; it measures reliability directly.
A run that ends without an answer counts as incorrect and never as an abstention. FC uses SubEM against the original
labels; MEME uses its official judging prompts with Claude Haiku~5.5 as the judge, which is not among the evaluated
backbones and agrees with 140 of the 144 human labels that MEME releases (Appendix~\ref{app:judge}). We also report
tokens per question and, to weigh cost against effect, tokens per correct answer, which charges a method for every
question it gets wrong or leaves unanswered. More details are provided in Appendix~\ref{app:setup}.

\subsection{Main Results}

\begin{table*}[t]
\centering
\caption{Main results. \name{} has the best average accuracy, wrong-answer rate and cost per correct answer with every
backbone, and it is the only method with over 80\% correct and under 15\% wrong answers in every setting. Acc: correct
answers, an abstention counting as correct exactly when the evidence does not determine the answer (\%; SubEM on
FactConsolidation). Wr.: answers that assert a wrong value (\%), in red from 20\%. T/C: thousands of tokens the backbone
processes per question (Appendix~\ref{app:setup}) divided by Acc, which charges a method for every question it misses.
Avg.: mean of the six columns. Bold: best per column and backbone; underlined: second best.}
\label{tab:main}
\tabstyle
\begin{tabular*}{\textwidth}{@{\extracolsep{\fill}}l ccc ccc ccc ccc ccc ccc c ccc@{}}
\toprule
 & \multicolumn{6}{c}{MEME (1,168 questions)} & \multicolumn{6}{c}{FactConsolidation (600)} & \multicolumn{6}{c}{FC-PO (586)} && \multicolumn{3}{c}{Avg.}\\
\cmidrule(lr){2-7}\cmidrule(lr){8-13}\cmidrule(lr){14-19}\cmidrule(l){21-23}
 & \multicolumn{3}{c}{opencode} & \multicolumn{3}{c}{mini-swe-agent} & \multicolumn{3}{c}{opencode} & \multicolumn{3}{c}{mini-swe-agent} & \multicolumn{3}{c}{opencode} & \multicolumn{3}{c}{mini-swe-agent} && \multicolumn{3}{c}{all six}\\
\cmidrule(lr){2-4}\cmidrule(lr){5-7}\cmidrule(lr){8-10}\cmidrule(lr){11-13}\cmidrule(lr){14-16}\cmidrule(lr){17-19}
Method & Acc$\uparrow$ & Wr.$\downarrow$ & T/C$\downarrow$ & Acc$\uparrow$ & Wr.$\downarrow$ & T/C$\downarrow$ & Acc$\uparrow$ & Wr.$\downarrow$ & T/C$\downarrow$ & Acc$\uparrow$ & Wr.$\downarrow$ & T/C$\downarrow$ & Acc$\uparrow$ & Wr.$\downarrow$ & T/C$\downarrow$ & Acc$\uparrow$ & Wr.$\downarrow$ & T/C$\downarrow$ && Acc$\uparrow$ & Wr.$\downarrow$ & T/C$\downarrow$\\
\midrule
\multicolumn{22}{@{}l}{\emph{GPT-6 Luna}}\\
\hspace{0.6em}Full context & \underline{70.6} & \textcolor{red}{27.7} & 56.8 & \underline{67.6} & \textcolor{red}{30.0} & 79.1 & 63.8 & \textcolor{red}{35.2} & 217.5 & 48.3 & \textcolor{red}{51.3} & 289.4 & 50.5 & \textcolor{red}{45.2} & 481.6 & 49.5 & \textcolor{red}{45.6} & 516.9 && 58.4 & \textcolor{red}{39.2} & 273.5\\
\hspace{0.6em}File + grep & 49.1 & \textcolor{red}{29.1} & 149.4 & 60.4 & \textcolor{red}{35.5} & 24.5 & 42.3 & \textcolor{red}{57.2} & 654.7 & 77.7 & \textcolor{red}{21.7} & 15.1 & 31.4 & \textcolor{red}{25.6} & 436.9 & 83.1 & 11.1 & 18.5 && 57.3 & \textcolor{red}{30.0} & 216.5\\
\hspace{0.6em}BM25 & 57.0 & \textcolor{red}{37.5} & 27.2 & 56.4 & \textcolor{red}{34.5} & 22.3 & 71.2 & \textcolor{red}{27.3} & 27.5 & 78.3 & \textcolor{red}{21.3} & \textbf{5.8} & \underline{67.1} & \underline{15.7} & \underline{24.7} & \underline{83.8} & \underline{10.2} & \underline{6.6} && \underline{69.0} & \textcolor{red}{24.4} & 19.0\\
\hspace{0.6em}Mem0 & 58.9 & \textcolor{red}{37.8} & 26.0 & 62.1 & \textcolor{red}{34.0} & \underline{10.4} & 46.0 & \textcolor{red}{53.7} & 53.9 & 44.2 & \textcolor{red}{55.8} & 20.7 & 44.0 & \textcolor{red}{32.9} & 45.9 & 50.9 & \textcolor{red}{28.0} & 20.5 && 51.0 & \textcolor{red}{40.4} & 29.6\\
\hspace{0.6em}Valid-time overwrite & 66.6 & \textcolor{red}{\underline{25.9}} & \underline{20.9} & 66.4 & \textcolor{red}{\underline{27.1}} & 10.7 & \underline{80.5} & \textbf{11.2} & \textbf{20.4} & \textbf{82.5} & \underline{16.7} & 7.8 & 57.0 & \textcolor{red}{30.9} & 27.0 & 57.0 & \textcolor{red}{31.9} & 11.6 && 68.3 & \textcolor{red}{\underline{23.9}} & \underline{16.4}\\
\hspace{0.6em}PRA & 39.3 & \textcolor{red}{47.9} & 46.6 & 34.0 & \textcolor{red}{47.7} & 34.7 & 64.7 & \textcolor{red}{24.7} & 31.0 & 69.7 & \textcolor{red}{28.7} & 14.7 & 51.4 & \textcolor{red}{24.4} & 34.9 & 51.7 & \textcolor{red}{29.2} & 19.5 && 51.8 & \textcolor{red}{33.8} & 30.3\\
\hspace{0.6em}CoMMA & 42.6 & \textcolor{red}{48.2} & 41.3 & 44.3 & \textcolor{red}{51.3} & 24.8 & 53.2 & \textcolor{red}{27.8} & 34.4 & 57.3 & \textcolor{red}{31.5} & 11.1 & 55.3 & \textcolor{red}{23.5} & 30.5 & 57.5 & \textcolor{red}{30.0} & 11.5 && 51.7 & \textcolor{red}{35.4} & 25.6\\
\hspace{0.6em}\textbf{CertMem (ours)} & \textbf{84.3} & \textbf{6.8} & \textbf{16.4} & \textbf{86.1} & \textbf{6.2} & \textbf{8.2} & \textbf{81.7} & \underline{11.5} & \underline{20.5} & \underline{82.3} & \textbf{10.8} & \underline{7.4} & \textbf{92.8} & \textbf{1.5} & \textbf{16.9} & \textbf{94.0} & \textbf{1.2} & \textbf{5.9} && \textbf{86.9} & \textbf{6.3} & \textbf{12.5}\\
\midrule
\multicolumn{22}{@{}l}{\emph{GLM-5.3 Flash}}\\
\hspace{0.6em}Full context & 69.3 & \textcolor{red}{27.9} & 61.1 & 70.4 & \textcolor{red}{27.1} & 63.2 & 53.3 & \underline{12.5} & 283.8 & 55.0 & 10.7 & 721.1 & 52.4 & 11.8 & 480.6 & 52.7 & 11.3 & 1250.3 && 58.8 & 16.9 & 476.7\\
\hspace{0.6em}File + grep & 69.2 & \textcolor{red}{29.3} & 158.8 & \underline{73.9} & \textcolor{red}{\underline{23.8}} & 57.0 & \textbf{84.2} & 14.8 & 330.6 & \textbf{82.5} & 14.7 & \textbf{57.3} & \underline{91.0} & \underline{5.1} & 279.8 & \underline{88.4} & \underline{4.9} & \underline{83.9} && \underline{81.5} & \underline{15.4} & 161.2\\
\hspace{0.6em}BM25 & 64.2 & \textcolor{red}{31.5} & 38.0 & 72.1 & \textcolor{red}{24.7} & 124.5 & 80.7 & 18.0 & 44.2 & \underline{82.2} & 14.5 & \underline{61.0} & 89.6 & 5.8 & \underline{30.5} & \textbf{90.3} & 6.5 & \textbf{44.6} && 79.8 & 16.8 & \underline{57.1}\\
\hspace{0.6em}Mem0 & 63.1 & \textcolor{red}{30.9} & 28.8 & 68.2 & \textcolor{red}{25.9} & 37.0 & 47.3 & \textcolor{red}{48.8} & 191.3 & 47.2 & \textcolor{red}{31.0} & 699.1 & 48.6 & 13.3 & 67.7 & 46.4 & 16.2 & 240.6 && 53.5 & \textcolor{red}{27.7} & 210.7\\
\hspace{0.6em}Valid-time overwrite & \underline{70.9} & \textcolor{red}{\underline{26.0}} & \underline{25.0} & 72.6 & \textcolor{red}{24.5} & \underline{18.4} & \underline{83.0} & 15.3 & \underline{39.1} & 79.7 & 10.2 & 118.6 & 55.5 & \textcolor{red}{32.4} & 44.2 & 47.4 & \textcolor{red}{33.4} & 353.1 && 68.2 & \textcolor{red}{23.6} & 99.7\\
\hspace{0.6em}PRA & 44.3 & \textcolor{red}{30.0} & 75.6 & 44.5 & \textcolor{red}{30.4} & 189.6 & 77.2 & \textcolor{red}{20.3} & 49.5 & 63.2 & \textbf{6.2} & 168.4 & 50.2 & \textcolor{red}{33.6} & 75.6 & 26.5 & 14.2 & 613.0 && 51.0 & \textcolor{red}{22.4} & 195.3\\
\hspace{0.6em}CoMMA & 47.3 & \textcolor{red}{36.9} & 47.2 & 53.6 & \textcolor{red}{34.2} & 109.4 & 62.5 & \textcolor{red}{22.3} & 39.6 & 73.2 & 13.7 & 87.5 & 59.4 & \textcolor{red}{21.7} & 40.3 & 56.3 & 13.1 & 182.6 && 58.7 & \textcolor{red}{23.6} & 84.4\\
\hspace{0.6em}\textbf{CertMem (ours)} & \textbf{90.2} & \textbf{5.7} & \textbf{19.8} & \textbf{90.2} & \textbf{6.3} & \textbf{18.3} & \underline{83.0} & \textbf{12.2} & \textbf{31.2} & 80.3 & \underline{10.0} & 92.1 & \textbf{94.2} & \textbf{1.2} & \textbf{24.1} & 86.0 & \textbf{3.8} & 110.1 && \textbf{87.3} & \textbf{6.5} & \textbf{49.3}\\
\midrule
\multicolumn{22}{@{}l}{\emph{DeepSeek V4.1 Flash}}\\
\hspace{0.6em}Full context & 72.7 & \textcolor{red}{25.6} & 59.3 & \underline{78.8} & \underline{19.0} & 62.1 & 60.3 & \textbf{6.0} & 249.0 & 60.2 & \textbf{4.3} & 690.5 & 47.6 & 17.7 & 522.6 & 59.6 & 6.3 & 1134.3 && 63.2 & \underline{13.2} & 453.0\\
\hspace{0.6em}File + grep & \underline{74.0} & \textcolor{red}{\underline{25.3}} & 101.1 & 75.9 & \textcolor{red}{23.1} & 56.3 & \textbf{86.0} & \underline{13.3} & 127.5 & \textbf{87.7} & 10.7 & \textbf{39.2} & \underline{92.7} & \underline{4.8} & 108.9 & \textbf{96.2} & \underline{1.9} & \textbf{35.0} && \underline{85.4} & 13.2 & 78.0\\
\hspace{0.6em}BM25 & 69.3 & \textcolor{red}{28.5} & 63.8 & 71.2 & \textcolor{red}{25.2} & 161.1 & 85.3 & 14.2 & \textbf{63.5} & \underline{87.0} & 9.2 & \underline{44.3} & 91.0 & 6.7 & \underline{57.0} & \underline{94.5} & 2.7 & \underline{39.7} && 83.1 & 14.4 & \underline{71.5}\\
\hspace{0.6em}Mem0 & 64.0 & \textcolor{red}{33.6} & 55.2 & 64.4 & \textcolor{red}{31.8} & 93.7 & 66.5 & \textcolor{red}{32.5} & 913.6 & 20.7 & 9.2 & 2434.9 & 76.6 & 10.9 & 93.9 & 75.9 & 7.5 & 102.4 && 61.4 & \textcolor{red}{20.9} & 615.6\\
\hspace{0.6em}Valid-time overwrite & 72.5 & \textcolor{red}{26.1} & \underline{25.4} & 72.2 & \textcolor{red}{26.5} & \underline{11.2} & 85.3 & 14.3 & 97.1 & 85.0 & \underline{7.7} & 57.3 & 56.5 & \textcolor{red}{34.8} & 222.6 & 51.5 & \textcolor{red}{34.1} & 137.7 && 70.5 & \textcolor{red}{23.9} & 91.9\\
\hspace{0.6em}PRA & 43.3 & \textcolor{red}{45.3} & 171.8 & 42.8 & \textcolor{red}{41.4} & 133.5 & 84.0 & 14.7 & 153.6 & 81.2 & 8.7 & 72.4 & 53.1 & \textcolor{red}{32.3} & 493.2 & 45.4 & \textcolor{red}{26.3} & 205.2 && 58.3 & \textcolor{red}{28.1} & 204.9\\
\hspace{0.6em}CoMMA & 47.9 & \textcolor{red}{44.7} & 60.4 & 50.0 & \textcolor{red}{39.2} & 80.4 & 73.2 & \textcolor{red}{21.2} & 86.6 & 71.2 & 19.2 & 66.1 & 59.4 & \textcolor{red}{24.7} & 78.0 & 59.0 & \textcolor{red}{23.7} & 64.7 && 60.1 & \textcolor{red}{28.8} & 72.7\\
\hspace{0.6em}\textbf{CertMem (ours)} & \textbf{93.1} & \textbf{5.1} & \textbf{20.9} & \textbf{94.7} & \textbf{4.1} & \textbf{10.0} & \underline{85.5} & 14.0 & \underline{84.6} & 85.3 & 8.3 & 53.3 & \textbf{96.2} & \textbf{1.4} & \textbf{56.7} & 92.7 & \textbf{1.0} & 39.9 && \textbf{91.2} & \textbf{5.7} & \textbf{44.2}\\

\bottomrule
\end{tabular*}
\end{table*}

\textbf{\name{} achieves the best overall performance.} As shown in Table~\ref{tab:main}, \name{} has the highest
average accuracy, the lowest average wrong-answer rate and the fewest tokens per correct answer with every backbone;
with GLM-5.3 Flash, for example, it answers 87.3\% of the questions correctly with 6.5\% wrong answers, against 81.5\%
and 15.4\% for File + grep, the strongest baseline. In particular, \name{} is the only method that answers over 80\% of
the questions correctly with under 15\% wrong answers in all 18 settings, whereas no baseline meets either bound in more
than half of them. This is because its answers depend on the semantics of the memory rather than on how well the
backbone reads conflicting text, so it stays reliable with every backbone.

\textbf{\name{} gives the fewest wrong answers when facts evolve.} As shown in Table~\ref{tab:main}, on MEME \name{} achieves the highest accuracy and the lowest wrong-answer rate with every backbone
in both harnesses, at 4.1--6.8\% wrong answers
compared with 19.0--51.3\% for the baselines. In particular, the baselines succeed on static recall but fail on the
evolving tasks: after a dependency changes, they repeat the old value (absence: at most 34\% for the best baseline versus
79--91\% for \name), and after a deletion most of them still reveal the deleted value. This is because none of them represents
that a value holds only while its source does: a newer statement replaces an older one, but nothing replaces a
value whose support has silently gone. \name{} encodes the dependency as a rule, so a change of the source yields a
derived version that outranks the stale one.

\textbf{\name{} matches the best resolution under a total order and stays reliable under a partial order.} On
FactConsolidation, where every conflict has a winner, \name{} is on par with the strongest baselines, within 2.4 points of
the most accurate one with every backbone and harness; on FC-PO, its wrong-answer rate is the lowest with every backbone and harness (1.0--3.8\%), whereas
valid-time overwrite and the read-time resolutions give wrong answers on 13.1--34.8\% of the questions. This is because a single-winner policy must order versions that the evidence leaves
unordered, and every such choice is a guess that is reported as fact. Notably, \name{} reads 2--46$\times$ fewer
tokens per question than full-context reading (Table~\ref{tab:tokens}), and on MEME and FC-PO it needs the fewest tokens per correct answer in
ten of the twelve settings, since the agent reads a short answer instead of the history. These results verify that answering only what every repair supports turns the most
common silent errors of agent memory into explicit, explained abstentions that an agent can act on.

\begin{table*}[t]
\centering
\caption{Results on FactConsolidation (total order; SubEM against the original labels) and FC-PO (partial order;
accuracy and wrong-answer rate) by memory size, with GPT-6 Luna averaged over the two harnesses.
The best result in each column is in bold and the second best is underlined.}
\label{tab:fc}
\tabstyle
\begin{tabular*}{\textwidth}{@{\extracolsep{\fill}}l ccc ccc ccc@{}}
\toprule
 & \multicolumn{3}{c}{FactConsolidation: SubEM$\uparrow$} & \multicolumn{3}{c}{FC-PO: Acc$\uparrow$} & \multicolumn{3}{c}{FC-PO: Wr.$\downarrow$} \\
\cmidrule(lr){2-4}\cmidrule(lr){5-7}\cmidrule(l){8-10}
Method & 32K & 64K & 262K & 32K & 64K & 262K & 32K & 64K & 262K\\
\midrule
Full context & 69.0 & 61.5 & 37.8 & 64.9 & 52.0 & 32.8 & 32.3 & 41.0 & 63.3\\
File + grep & 65.2 & 59.2 & 55.5 & 56.9 & 57.0 & 57.8 & 24.1 & 20.6 & \underline{10.2}\\
BM25 & 78.5 & 76.0 & 69.8 & \underline{77.2} & \underline{74.9} & \underline{74.2} & \underline{12.6} & \underline{12.8} & 13.5\\
Mem0 & 44.8 & 47.8 & 42.8 & 45.4 & 53.0 & 43.8 & 34.4 & 23.4 & 33.9\\
Valid-time overwrite & \underline{84.2} & \underline{86.8} & \underline{73.5} & 58.2 & 56.5 & 56.2 & 30.8 & 32.9 & 30.5\\
PRA & 69.2 & 69.2 & 63.0 & 53.8 & 48.5 & 52.3 & 26.9 & 27.6 & 25.8\\
CoMMA & 55.8 & 57.2 & 52.8 & 56.2 & 55.3 & 57.8 & 25.9 & 29.1 & 25.3\\
\textbf{CertMem (ours)} & \textbf{84.8} & \textbf{87.2} & \textbf{74.0} & \textbf{95.6} & \textbf{94.2} & \textbf{90.4} & \textbf{1.0} & \textbf{0.3} & \textbf{2.9}\\
\bottomrule
\end{tabular*}
\end{table*}

\begin{table}[t]
\centering
\caption{Thousands of tokens the backbone processes per question in Table~\ref{tab:main} (the agent's prompts, fresh and
cached, outputs and reasoning, and the memory's own model calls while answering). oc: opencode; mini: mini-swe-agent.}
\label{tab:tokens}
\tabstyle
\begin{tabular*}{\columnwidth}{@{\extracolsep{\fill}}l rrrrrr@{}}
\toprule
 & \multicolumn{2}{c}{MEME} & \multicolumn{2}{c}{FC} & \multicolumn{2}{c}{FC-PO}\\
\cmidrule(lr){2-3}\cmidrule(lr){4-5}\cmidrule(l){6-7}
Method & oc & mini & oc & mini & oc & mini\\
\midrule
\multicolumn{7}{@{}l}{\emph{GPT-6 Luna}}\\
\hspace{0.6em}Full context & 40.1 & 53.5 & 138.8 & 139.9 & 243.2 & 255.8\\
\hspace{0.6em}File + grep & 73.3 & 14.8 & 277.2 & 11.8 & 137.2 & 15.4\\
\hspace{0.6em}BM25 & 15.5 & 12.6 & 19.6 & 4.5 & 16.5 & 5.6\\
\hspace{0.6em}Mem0 & 15.3 & 6.5 & 24.8 & 9.2 & 20.2 & 10.4\\
\hspace{0.6em}Valid-time overwrite & 13.9 & 7.1 & 16.4 & 6.4 & 15.4 & 6.6\\
\hspace{0.6em}PRA & 18.3 & 11.8 & 20.0 & 10.3 & 17.9 & 10.1\\
\hspace{0.6em}CoMMA & 17.6 & 11.0 & 18.3 & 6.4 & 16.9 & 6.6\\
\hspace{0.6em}\textbf{CertMem (ours)} & 13.8 & 7.1 & 16.7 & 6.1 & 15.7 & 5.6\\
\midrule
\multicolumn{7}{@{}l}{\emph{GLM-5.3 Flash}}\\
\hspace{0.6em}Full context & 42.3 & 44.5 & 151.3 & 396.6 & 251.8 & 659.3\\
\hspace{0.6em}File + grep & 109.8 & 42.1 & 278.3 & 47.2 & 254.5 & 74.2\\
\hspace{0.6em}BM25 & 24.4 & 89.7 & 35.6 & 50.1 & 27.3 & 40.2\\
\hspace{0.6em}Mem0 & 18.2 & 25.2 & 90.5 & 329.7 & 32.9 & 111.7\\
\hspace{0.6em}Valid-time overwrite & 17.7 & 13.3 & 32.4 & 94.5 & 24.5 & 167.5\\
\hspace{0.6em}PRA & 33.5 & 84.4 & 38.2 & 106.4 & 37.9 & 162.1\\
\hspace{0.6em}CoMMA & 22.3 & 58.6 & 24.7 & 64.0 & 23.9 & 102.8\\
\hspace{0.6em}\textbf{CertMem (ours)} & 17.9 & 16.5 & 25.9 & 74.0 & 22.7 & 94.7\\
\midrule
\multicolumn{7}{@{}l}{\emph{DeepSeek V4.1 Flash}}\\
\hspace{0.6em}Full context & 43.1 & 48.9 & 150.2 & 415.5 & 248.8 & 675.5\\
\hspace{0.6em}File + grep & 74.8 & 42.8 & 109.6 & 34.4 & 100.9 & 33.7\\
\hspace{0.6em}BM25 & 44.2 & 114.7 & 54.2 & 38.6 & 51.8 & 37.5\\
\hspace{0.6em}Mem0 & 35.4 & 60.3 & 607.5 & 503.2 & 71.9 & 77.8\\
\hspace{0.6em}Valid-time overwrite & 18.5 & 8.1 & 82.9 & 48.7 & 125.8 & 71.0\\
\hspace{0.6em}PRA & 74.4 & 57.1 & 129.0 & 58.7 & 261.8 & 93.1\\
\hspace{0.6em}CoMMA & 29.0 & 40.2 & 63.4 & 47.0 & 46.3 & 38.2\\
\hspace{0.6em}\textbf{CertMem (ours)} & 19.4 & 9.4 & 72.3 & 45.5 & 54.6 & 37.0\\

\bottomrule
\end{tabular*}
\end{table}

\begin{table}[t]
\centering
\caption{Ablations of \name{} with GPT-6 Luna in opencode (Acc / Wr., \%). Semantics variants share the same
extracted facts; total priority keeps certain answers but orders every pair of versions (an undated version takes
the latest valid time written before it); --: not exercised.}
\label{tab:ablation}
\tabstyle
\begin{tabular*}{\columnwidth}{@{\extracolsep{\fill}}l cc cc@{}}
\toprule
 & \multicolumn{2}{c}{MEME} & \multicolumn{2}{c}{FC-PO 64K}\\
\cmidrule(lr){2-3}\cmidrule(lr){4-5}
Variant & Acc$\uparrow$ & Wr.$\downarrow$ & Acc$\uparrow$ & Wr.$\downarrow$\\
\midrule
\textbf{CertMem (full)} & 84.3 & 6.8 & 93.5 & 0.5\\
\addlinespace[2pt]
\hspace{0.6em}newest by arrival & 65.5 & 25.2 & 42.2 & 46.7\\
\hspace{0.6em}newest by valid time, no rules & 66.6 & 25.9 & 56.3 & 33.2\\
\hspace{0.6em}total priority & 84.3 & 6.8 & 79.4 & 14.6\\
\hspace{0.6em}without dependency rules & 65.9 & 25.0 & -- & --\\
\addlinespace[2pt]
\hspace{0.6em}without complete topics & 83.8 & 7.6 & -- & --\\
\hspace{0.6em}without query relaxation & -- & -- & 88.9 & 0.0\\
\hspace{0.6em}agent chains single lookups & 83.9 & 6.9 & 88.4 & 0.5\\
\bottomrule
\end{tabular*}
\end{table}

\subsection{Memory Size and Conflict Density}

\begin{figure}[tb]
  \centering
  \includegraphics[width=\columnwidth]{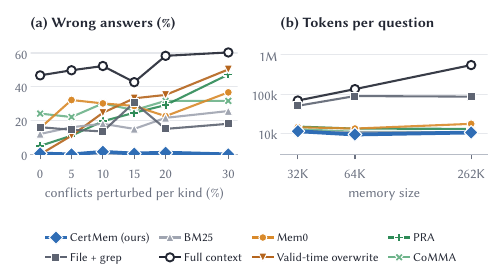}
  \caption{FC-PO with GPT-6 Luna. (a)~Wrong-answer rate at 64K in opencode against the share of conflicts perturbed in
  each of the three ways (15\% in FC-PO). (b)~Tokens per question against memory size (log scale), mean of the two
  harnesses; Figure~\ref{fig:teaser}(c) gives wrong answers against size.}
  \label{fig:scaling}
\end{figure}

\textbf{The gap widens as the memory grows and as conflicts become more frequent.} As shown in Table~\ref{tab:fc},
full-context reading loses 31.3 points of SubEM on FactConsolidation from 32K to 262K, whereas \name{} loses 10.8.
As shown in Figure~\ref{fig:teaser}(c), on FC-PO the wrong-answer rate of full-context reading rises from
32.3\% at 32K to 63.3\% at 262K, while \name{} stays below 3\%. As shown in Figure~\ref{fig:scaling}(a), the
single-winner rules fail exactly where the evidence is partial: without perturbation every conflict has one winner, and
valid-time overwrite and PRA err on 0.0\% and 5.0\% of the questions, but as the perturbed share grows to 30\% their
wrong-answer rates climb to 50.3\% and 47.2\%. The other baselines err on 12.1--46.7\% of the questions even without
perturbation, whereas \name{} stays at or below 1.5\% at every share. As shown in Figure~\ref{fig:scaling}(b), the tokens that \name{} reads per
question stay flat at about 11K, whereas full-context reading grows linearly, to 551K at 262K, since the agent reads the tool's short answer instead of the entire stored history, which full context re-reads.

\subsection{Ablation Study}\label{sec:ablation}

\textbf{Impact of the semantics.} To validate that the gains come from certain answers rather than from extraction, we
keep \name's extracted facts and replace only the semantics with newest-by-arrival or newest-by-valid-time, which, as
single-winner policies, also leave rules unused. As shown in Table~\ref{tab:ablation}, the wrong-answer rate on MEME
rises from 6.8\% to 25.2\% and 25.9\%, and on FC-PO from 0.5\% to 46.7\% and 33.2\%, which isolates the semantics as
the source of reliability. Keeping certain answers, rules and deletions but forcing a total priority raises the FC-PO wrong-answer rate from 0.5\% to
14.6\%: the partial order itself is what keeps the answers sound when the evidence leaves versions unordered.

\textbf{Impact of dependency rules.} Removing rules raises the wrong-answer rate on MEME from 6.8\% to 25.0\%, and
one-hop cascade and absence accuracy falls from 68\% and 79\% to 0\% and 4\%. This is because a dependent value that
nobody restates keeps its old version, which no newer statement outranks.

\textbf{Impact of the query layer.} Returning every certain fact about a topic raises MEME's aggregation accuracy from
62\% to 70\% and lowers its wrong-answer rate from 7.6\% to 6.8\%, because the translator often selects only some of the
attributes that a topic covers. Relaxation adds 4.6 points of accuracy on FC-PO at 64K while the wrong-answer rate
stays below 1\%, as all readings must agree.

\textbf{Impact of the tool interface.} When the tool answers one step at a time and the agent must chain the steps
itself, accuracy on FC-PO drops by 5.1 points while the wrong-answer rate stays at 0.5\%. This is because the agent
often fails to split the question into the steps the memory stores, whereas the engine follows every admissible
reading of the whole path. On MEME, whose questions mostly take one step, accuracy changes by only 0.4 points and
the wrong-answer rate by 0.1. The path therefore belongs inside the engine, not in the agent, which commits to one split.

\subsection{Mechanism Analysis}
\textbf{Order independence in practice.} Re-inserting the extracted FC-PO facts in three random write orders and
replaying the agents' memory calls leaves every answer of \name{} unchanged, as Proposition~\ref{prop:order} predicts,
whereas newest-by-arrival changes 47.1\% of its answers.
\textbf{Where the remaining errors come from.} On FactConsolidation and FC-PO with GPT-6 Luna, 44.0\% of the errors of
\name{} are questions whose label the context does not support; the rest come from extraction (32.4\%), query
translation (17.4\%) and the agent departing from the tool's answer (6.1\%), and none from entity linking or the engine
(Appendix~\ref{app:errors}).

\section{Conclusion}
We revealed that existing agent memories assume every conflict has a single winner, and showed that
this assumption fails silently under partially ordered evidence, dependency changes and deletions. We proposed \name, which confines the LLM to extraction and query translation and
answers with the certain answers of a prioritized repair semantics with keys, dependency rules and deletions.
Experiments on three benchmarks, two harnesses and three backbones showed that \name{} gives far fewer wrong
answers at a fraction of the reading cost, revealing that the reliability of agent memory is best decided by database
semantics rather than by the judgment of the LLM that reads the memory.

\bibliographystyle{ACM-Reference-Format}
\bibliography{refs}

\appendix
\section{Proofs}\label{app:proofs}

\subsection{Notation}
We use the notation of Section~\ref{sec:problem}. For a version $f = (s, a, v)$ we write $\val(f) = v$ and call $(s,a)$
its key; for a set $F$ of versions, $\val(F) = \{\val(f) : f \in F\}$ and
\begin{equation}\label{eq:max}
\maxs F = \{f \in F : \nexists g \in F,\ g \succ f\}.
\end{equation}
A repair $R$ assigns to every single-valued key $(s,a)$ a version $R(s,a) \in \B_{s,a}$, or $\none$ if the block has no
version, and keeps every multi-valued block whole; we identify $R$ with the set of versions it keeps and set
$\val(\none) = \none$. A tombstone is a version with value $\dagger$ and needs no special treatment. Following~\citet{staworko2012prioritized}, a repair $R'$ \emph{improves} $R$, written $R' \gg R$, if
\begin{equation}\label{eq:improve}
\exists f' \in R' \setminus R \;\; \forall g \in R \setminus R' :\ f' \succ g,
\end{equation}
and $R$ is \emph{preferred} if no repair improves it. A rooted path query $q = (s_0; a_1, \dots, a_k)$ is evaluated in $R$
by the walk
\begin{equation}\label{eq:walk}
\begin{aligned}
x_0 &= s_0, \qquad q(R) = x_k,\\
x_i &= \begin{cases} \val\bigl(R(x_{i-1}, a_i)\bigr) & \text{if } x_{i-1} \neq \none,\\ \none & \text{otherwise,}\end{cases}
\end{aligned}
\end{equation}
so that $v$ is the certain answer iff $q(R) = v$ for every $R \in \Rep(\M)$, and no value is certain if
$q(R) = \none$ for some $R$. Every step below reads a single-valued attribute; a multi-valued block is the same in every
repair, so its values are certain. Pooled steps and query relaxation (Section~\ref{sec:method}) only add readings that
must agree, so the statements below apply to each reading.

\begin{lemma}\label{lem:order}
The priority $\succ$ is a strict partial order on every block.
\end{lemma}

\begin{proof}
By~\eqref{eq:priority}, $f \succ g$ implies $\rho(f) \geq \rho(g)$, with equality only if $\tau(f), \tau(g) \neq \bot$ and
$\tau(f) > \tau(g)$. Irreflexivity follows, since neither $\rho(f) > \rho(f)$ nor $\tau(f) > \tau(f)$ holds. For
transitivity, let $f \succ g$ and $g \succ h$, so that $\rho(f) \geq \rho(g) \geq \rho(h)$. If one of the two
inequalities is strict, then $\rho(f) > \rho(h)$ and $f \succ h$. Otherwise $\rho(f) = \rho(g) = \rho(h)$, all three
versions are dated, and $\tau(f) > \tau(g) > \tau(h)$; again $f \succ h$.
\end{proof}

\subsection{Possible Values}

\begin{proof}[Proof of Proposition~\ref{prop:poss}]
We first show that, without rules,
\begin{equation}\label{eq:product}
\Rep(\M) = \bigl\{ R : R(s,a) \in \maxs \B_{s,a} \text{ for every } (s,a) \in K \bigr\},
\end{equation}
where $K$ is the set of single-valued keys whose blocks are nonempty.
($\subseteq$) Let $R$ be preferred, and suppose that $g = R(s,a)$ is outranked by some $f' \in \B_{s,a}$. The repair
$R' = (R \setminus \{g\}) \cup \{f'\}$ satisfies $R' \setminus R = \{f'\}$, $R \setminus R' = \{g\}$ and $f' \succ g$, so
$R' \gg R$ by~\eqref{eq:improve}, a contradiction.
($\supseteq$) Let $R$ choose a maximal version in every block, and suppose that $R' \gg R$ through
$f' \in R' \setminus R$. Every repair keeps the multi-valued blocks whole, so $f'$ lies in a single-valued block
$\B_{s,a}$, and $g = R(s,a) \neq f'$. Since $R'$ keeps exactly one version of $\B_{s,a}$, namely $f'$, we have
$g \in R \setminus R'$, hence $f' \succ g$, which contradicts $g \in \maxs \B_{s,a}$.

By~\eqref{eq:product}, the repairs choose independently in different blocks, and $\poss(\B) = \val(\maxs \B)$. It
remains to prove
\begin{equation}\label{eq:poss}
\begin{aligned}
\val(\maxs \B) = \bigl\{ v :{}& \exists f \in \B\ \bigl( \val(f) = v\ \land{}\\
&\forall g \in \B\ (g \succ f \Rightarrow \val(g) = v) \bigr) \bigr\}.
\end{aligned}
\end{equation}
The inclusion $\subseteq$ holds because no $g \in \B$ outranks a maximal $f$. Conversely, let $f$ witness the right-hand
side for $v$, and put $U = \{f\} \cup \{h \in \B : h \succ f\}$; every element of $U$ has value $v$. Since $U$ is finite
and nonempty and $\succ$ is a strict partial order (Lemma~\ref{lem:order}), $U$ has a $\succ$-maximal element $h^*$. If
some $g \in \B$ had $g \succ h^*$, then $g \succ f$, either directly ($h^* = f$) or by transitivity ($h^* \succ f$), so
$g \in U$, contrary to the choice of $h^*$. Hence $h^* \in \maxs \B$ and $v = \val(h^*) \in \val(\maxs \B)$.
\end{proof}

\subsection{Rules and Branches}
\begin{algorithm}[t]
\caption{Certain answer to a rooted path query}\label{alg:certain}
\footnotesize
\begin{algorithmic}[1]
\Require $\M$ with keys, priority $\succ$, acyclic rules; query $(s_0; A_1, \dots, A_k)$, each $A_i$ a synonym set
\Function{Branches}{$s, a$} \Comment{derived versions, one set per choice of sources}
  \State $\mathcal{D} \gets \{\emptyset\}$
  \For{each rule $r = (\B_{s,a} \Leftarrow \B_{s',a'};\, c,\, w)$}
    \State $O \gets \emptyset$
    \For{each version $x$ of $(s', a')$ that a repair may choose, or $\none$}
      \If{$x = \none$ \textbf{or} $\val(x)$ matches $c$} $O \gets O \cup \{\emptyset\}$
      \Else\ $O \gets O \cup \{\{(s, a, w \text{ or } \bot_v) \text{ at } \tau(x)\}\}$
      \EndIf
    \EndFor
    \State $\mathcal{D} \gets \{D \cup o : D \in \mathcal{D},\ o \in O\}$
  \EndFor
  \State \Return $\mathcal{D}$
\EndFunction
\Function{Poss}{$s, A$} \Comment{possible values; $\none$: some repair has no version}
  \State $P \gets \emptyset$
  \For{each choice of one $D_a \in \textsc{Branches}(s, a)$ per $a \in A$}
    \State $F \gets \bigcup_{a \in A} (\B_{s,a} \cup D_a)$ \Comment{one branch}
    \State $V \gets \{\val(f) : f \in F,\ \nexists g \in F,\ \val(g) \neq \val(f),\ g \succ f\}$
    \State $P \gets P \cup V$; \textbf{if} $V = \emptyset$ \textbf{then} $P \gets P \cup \{\none\}$
  \EndFor
  \State \Return $P$
\EndFunction
\State $W \gets \{(s_0, \emptyset)\}$; $\mathit{dead} \gets$ false \Comment{current value, choices made}
\For{$i = 1$ to $k$}
  \State $W' \gets \emptyset$
  \For{each $(x, C) \in W$}
    \If{$(x, A_i) \in \operatorname{dom} C$} $W' \gets W' \cup \{(C(x, A_i), C)\}$; \textbf{continue}
    \EndIf
    \State $P \gets \textsc{Poss}(x, A_i)$; \textbf{if} $P = \emptyset$ \textbf{or} $\none \in P$ \textbf{then} $\mathit{dead} \gets$ true
    \For{$v \in P \setminus \{\none\}$} $W' \gets W' \cup \{(v, C[(x, A_i) \mapsto v])\}$
    \EndFor
  \EndFor
  \State $W \gets W'$
\EndFor
\If{$|\{v : (v, \cdot) \in W\}| = 1$ \textbf{and not} $\mathit{dead}$} \Return that value
\Else\ \Return \undet{} with its reason
\EndIf
\end{algorithmic}
\end{algorithm}

Fix a topological order of the rule graph. A rule $r = (\B_{s,a} \Leftarrow \B_{s',a'};\, c,\, w)$ stated at time
$\tau(r)$ turns the version $x$ chosen for its source $\mathrm{src}(r) = (s',a')$ into
\begin{equation}\label{eq:derive}
D_r(x) = \begin{cases} \emptyset & \text{if } x = \none \text{ or } \val(x) = c,\\ \{d_r(x)\} & \text{otherwise,} \end{cases}
\end{equation}
where $d_r(x) = (s, a, w)$, or $(s, a, \bot_v)$ when $r$ declares no replacement, has trust $\rho(x)$ and valid time
$\max\{\tau(x), \tau(r)\}$, which is undated if $x$ is; a source holding $\bot_v$ differs from every $c$. A rule on a
multi-valued source adds the same set in every repair. A preferred repair chooses, in topological order,
\begin{equation}\label{eq:rulerepair}
\begin{aligned}
R(s,a) &\in \maxs\bigl(\B_{s,a} \cup D_R(s,a)\bigr),\\
D_R(s,a) &= \textstyle\bigcup_{r \to (s,a)} D_r\bigl(R(\mathrm{src}(r))\bigr),
\end{aligned}
\end{equation}
and $R(s,a) = \none$ if the extended block is empty; this is the procedure of Section~\ref{sec:problem} written out,
with~\eqref{eq:product} applied to each extended block. Algorithm~\ref{alg:certain} does not know
$R(\mathrm{src}(r))$ and enumerates every option instead: along the topological order it computes the branches
$\mathcal{D}(s,a)$, the versions $X(s,a)$ that some branch keeps, and the possible values $P(s,a)$,
\begin{align}
\mathcal{D}(s,a) &= \Bigl\{ \textstyle\bigcup_{r \to (s,a)} D_r(x_r) : x_r \in X(\mathrm{src}(r)) \Bigr\}, \label{eq:branches}\\
X(s,a) &= \textstyle\bigcup_{D \in \mathcal{D}(s,a)} \maxs\bigl(\B_{s,a} \cup D\bigr) \cup N(s,a), \label{eq:X}\\
P(s,a) &= \val\bigl(X(s,a)\bigr), \label{eq:P}
\end{align}
with one $x_r$ chosen for every rule $r \to (s,a)$ in~\eqref{eq:branches}, and $N(s,a) = \{\none\}$ if
$\B_{s,a} \cup D = \emptyset$ for some $D \in \mathcal{D}(s,a)$, $N(s,a) = \emptyset$ otherwise.
By~\eqref{eq:poss}, applied to the set $F$ of one branch, the set $V$ in line~18 of Algorithm~\ref{alg:certain} equals
$\val(\maxs F)$, so the algorithm computes~\eqref{eq:P}; the priority is applied within a branch only.

\begin{example}\label{ex:medication}
Take the running example of Figure~\ref{fig:method}, with equal trust: $\B_{u,h} = \{h_1, h_2\}$ for the health
condition, $h_1 = (u, h, \text{lactose intol.})$ at Mar~7 and $h_2 = (u, h, \text{high b.p.})$ at Mar~19;
$\B_{u,m} = \{m_1\}$ with $m_1 = (u, m, \text{Quelmithin})$ at Mar~17; and the rule
$r = (\B_{u,m} \Leftarrow \B_{u,h};\, \text{lactose intol.},\, \text{multivitamin})$ with $\tau(r) = \text{Mar~17}$. Since
$h_2 \succ h_1$, we get $X(u,h) = \{h_2\}$, and~\eqref{eq:derive} gives $D_r(h_2) = \{d\}$, where
$d = (u, m, \text{multivitamin})$ has valid time $\max\{\tau(h_2), \tau(r)\}$, i.e., Mar~19. Hence
\begin{align*}
\mathcal{D}(u,m) &= \{\{d\}\}, \qquad \maxs\{m_1, d\} = \{d\},\\
P(u,m) &= \{\text{multivitamin}\},
\end{align*}
and the medication is certain. If the diagnosis $h_2$ were undated, $h_1$ and $h_2$ would be incomparable, so that
$X(u,h) = \{h_1, h_2\}$ and $\mathcal{D}(u,m) = \{\emptyset, \{d'\}\}$ with an undated $d'$; then
\begin{align*}
P(u,m) &= \val\bigl(\maxs\{m_1\}\bigr) \cup \val\bigl(\maxs\{m_1, d'\}\bigr)\\
&= \{\text{Quelmithin}, \text{multivitamin}\},
\end{align*}
and the answer is \undet, as it should be: the evidence does not say whether the condition changed.
\end{example}

\begin{lemma}[Coverage]\label{lem:cover}
For every $R \in \Rep(\M)$ and every key $(s,a)$, $R(s,a) \in X(s,a)$; hence $\val(R(s,a)) \in P(s,a)$.
\end{lemma}

\begin{proof}
By induction along the topological order. For every rule $r \to (s,a)$, the induction hypothesis gives
$R(\mathrm{src}(r)) \in X(\mathrm{src}(r))$, so $D_R(s,a) \in \mathcal{D}(s,a)$ by~\eqref{eq:branches}. By~\eqref{eq:rulerepair},
$R(s,a)$ is a maximal element of $\B_{s,a} \cup D_R(s,a)$, or $\none$ if this set is empty; in both cases
$R(s,a) \in X(s,a)$ by~\eqref{eq:X}.
\end{proof}

\subsection{Soundness and Maximality}
The walk of Algorithm~\ref{alg:certain} keeps pairs $(x, C)$ of a current value and a partial map $C$ from the keys
read so far to the values chosen for them. With $W_0 = \{(s_0, \emptyset)\}$, step $i$ computes
\begin{equation}\label{eq:W}
\begin{aligned}
W_i ={}& \bigl\{ (C(x, a_i), C) : (x, C) \in W_{i-1},\ (x, a_i) \in \operatorname{dom} C \bigr\}\\
\cup{}& \bigl\{ (v, C[(x, a_i) \mapsto v]) : (x, C) \in W_{i-1},\\
&\quad (x, a_i) \notin \operatorname{dom} C,\ v \in P(x, a_i) \setminus \{\none\} \bigr\},
\end{aligned}
\end{equation}
and the walk \emph{dies} if $\none \in P(x, a_i)$ for some such $(x, C)$ with $(x, a_i) \notin \operatorname{dom} C$. The
engine returns $v$ iff $\{x : (x, C) \in W_k\} = \{v\}$ and the walk never dies. A pair $(x, C)$ is \emph{consistent}
with $R$ if $C(y, b) = \val(R(y, b))$ for every $(y, b) \in \operatorname{dom} C$.

\begin{lemma}[Tracking]\label{lem:track}
For every $R \in \Rep(\M)$ and every $i \leq k$, either the walk dies within the first $i$ steps, or $x_i \neq \none$
and $W_i$ contains a pair $(x_i, C)$ consistent with $R$, where $x_i$ is given by~\eqref{eq:walk}.
\end{lemma}

\begin{proof}
By induction on $i$; the case $i = 0$ is $(s_0, \emptyset)$. Let $(x_{i-1}, C) \in W_{i-1}$ be consistent with $R$. If
$(x_{i-1}, a_i) \in \operatorname{dom} C$, consistency gives $C(x_{i-1}, a_i) = \val(R(x_{i-1}, a_i)) = x_i$, and
$(x_i, C) \in W_i$. Otherwise $x_i = \val(R(x_{i-1}, a_i)) \in P(x_{i-1}, a_i)$ by Lemma~\ref{lem:cover}: if
$x_i = \none$, the walk dies at step $i$; if not, $(x_i, C[(x_{i-1}, a_i) \mapsto x_i]) \in W_i$ is consistent with $R$.
\end{proof}

\begin{proof}[Proof of Theorem~\ref{thm:sound}]
\emph{Soundness.} Let the engine return $v$, so that the walk never dies and every pair in $W_k$ has value $v$. By
Lemma~\ref{lem:track}, every $R \in \Rep(\M)$ has $q(R) = x_k \neq \none$ with $(x_k, C) \in W_k$ for some $C$, hence
$q(R) = v$. Thus $v$ is the certain answer, for acyclic rules and hence for keys and deletions alone.

\emph{Maximality.} It suffices to show the converse of Lemma~\ref{lem:track}: for every $(x, C) \in W_k$ there is
$R \in \Rep(\M)$ with $q(R) = x$, and if the walk dies there is $R$ with $q(R) = \none$. Then a certain answer $v$ forces
$\{x : (x, C) \in W_k\} = \{v\}$ and a walk that never dies, and the engine returns $v$.

Without rules, $\mathcal{D}(s,a) = \{\emptyset\}$ and $P(s,a) = \val(\maxs \B_{s,a})$, together with $\none$ if
$\B_{s,a} = \emptyset$. Given $(x, C) \in W_k$, choose for every $(y, b) \in \operatorname{dom} C$ a version
$f_{y,b} \in \maxs \B_{y,b}$ with $\val(f_{y,b}) = C(y, b)$, which exists because $C(y, b) \in P(y, b)$, and any maximal
version in the other blocks. By~\eqref{eq:product} this is a preferred repair $R$; it agrees with $C$, so its walk
visits the keys of $\operatorname{dom} C$ in the order of~\eqref{eq:W} and $q(R) = x$. If the walk dies at a pair
$(x', C')$ because $\B_{x', a_i} = \emptyset$, the same construction for $C'$ yields $q(R) = \none$.

With rules, let every key have at most one source; the rule graph is then a forest. Write $\operatorname{anc}(s,a)$ for
the set of keys from which $(s,a)$ is reachable in the rule graph, $(s,a)$ included. By induction along the
topological order, every $f \in X(s,a)$ is chosen by some partial repair on $\operatorname{anc}(s,a)$ that
follows~\eqref{eq:rulerepair}: $f \in \maxs(\B_{s,a} \cup D_r(x))$ for the rule $r \to (s,a)$ and some
$x \in X(\mathrm{src}(r))$, which by the induction hypothesis is chosen by a partial repair on
$\operatorname{anc}(\mathrm{src}(r))$, and adding the choice $f$ at $(s,a)$ satisfies~\eqref{eq:rulerepair}. Now let
$(x, C) \in W_k$ read the distinct keys $\kappa_1, \dots, \kappa_m$. If
$\operatorname{anc}(\kappa_j) \cap \operatorname{anc}(\kappa_l) = \emptyset$ for $j \neq l$, the partial repairs that
choose a version of value $C(\kappa_j)$ at $\kappa_j$ live on disjoint sets of keys, each closed under taking sources;
their union is consistent with~\eqref{eq:rulerepair}, and completing it along the topological order gives a preferred
repair $R$ that agrees with $C$, so $q(R) = x$. A dying walk is realized in the same way. A single-step question reads
one key, so the condition holds.
\end{proof}

\begin{proof}[Proof of the claim on topic answers]
A topic answer for subject $s$ lists the pairs $(a, v)$ such that $v$ is the certain answer to the single-step query
$(s; a)$. By Theorem~\ref{thm:sound}, the engine returns exactly these values, so every listed value is certain and
every certain value of a selected key is listed.
\end{proof}

\begin{proof}[Proof of Proposition~\ref{prop:order}]
The quantities~\eqref{eq:derive}--\eqref{eq:W} are functions of the set $\M$, of $\succ$ and of the rules. Reordering
the stream by a permutation $\sigma$ leaves the set $\M$ unchanged and changes only the arrival positions $\pi$, which
do not occur in~\eqref{eq:priority}, so $\succ$ is unchanged. Statements about the same pair of dependent and source
keys are merged into one rule whose condition, replacement and time do not depend on their order.
Hence every quantity in~\eqref{eq:derive}--\eqref{eq:W}, and every answer, is the same for $\M$ and its
reordering.
\end{proof}

\begin{proof}[Proof of Theorem~\ref{thm:ptime}]
Let $n = |\M|$. By~\eqref{eq:max}, $\maxs F$ takes $O(|F|^2)$ comparisons. With at most one source per key, merged
rules give at most one rule into each key, so by~\eqref{eq:branches} a key has $|\mathcal{D}(s,a)| = O(n)$ branches,
and each extended block has $O(n)$ versions; hence $X(s,a)$ and $P(s,a)$ take $O(n \cdot n^2) = O(n^3)$ time, and all
keys together $O(n^4)$. If the condition of Theorem~\ref{thm:sound} holds, the engine is exact, and its walk keeps
$|W_i| \leq (n+1)^i$ pairs, so it runs in $O(k (n+1)^k + n^4)$ time.

Otherwise we decide the certain answer exactly. A repair determines one walk, which reads at most $k$ keys; there are
at most $(n+1)^k$ candidate walks, each an assignment of a value or $\none$ to the keys it reads. A candidate is
realized iff the following constraint satisfaction problem has a solution: the variables are the keys of
$A = \bigcup_j \operatorname{anc}(\kappa_j)$, the domain of a key is $X$ of that key, every rule edge $r : (s',a') \to (s,a)$
inside $A$ gives the binary constraint $R(s,a) \in \maxs(\B_{s,a} \cup D_r(R(s',a')))$ of~\eqref{eq:rulerepair}, and every
read key $\kappa_j$ gives the unary constraint $\val(R(\kappa_j)) = C(\kappa_j)$. Its constraint graph is a sub-forest of
the rule graph, with $O(n)$ variables and domains of size $O(n)$, so directional arc consistency from the leaves decides
it in $O(n \cdot n^2)$ time~\cite{freuder1982tree}. The certain answer is $v$ iff every realized candidate ends in $v$ and
none ends in $\none$, which takes
\begin{equation}\label{eq:ptime}
O\bigl((n+1)^k \cdot n^3 + n^4\bigr)
\end{equation}
time, a polynomial in $|\M|$ for a fixed query.
\end{proof}

\textbf{Implementation check.} We compare the engine with an explicit enumeration of preferred repairs that follows the
definition of Section~\ref{sec:problem} directly, on 50,000 random memories with three single-valued attributes and
one multi-valued attribute over two subjects, up to three versions per block, undated and equally trusted versions,
tombstones, and up to four rules, including rules on multi-valued and on derived sources; every rooted path query of
length one and two, with single or pooled steps, is checked (3,000,000 queries). The engine never returns a value
that some repair contradicts, and it returns every certain answer of the 509,909 queries that meet the condition of
Theorem~\ref{thm:sound}.

\section{Benchmarks}\label{app:data}
\textbf{FC-PO.} We start from the FactConsolidation contexts at 32K, 64K and 262K tokens and the MQuAKE templates that
generate them. Within each block of the stream, we perturb 15\% of the conflicts in each of three ways: (1)~a
\emph{late restatement}, which re-records an older value at a later position but with its original valid time; (2)~an
\emph{unverified report}, which adds a newer value from an untrusted source; and (3)~an \emph{undated latest fact},
which removes the valid time of the newest value. Each line is rendered as ``$k$. ($t{=}\ldots$, verified $|$
unverified rumor) sentence''. The generator enumerates the possible worlds of every block and labels a question with
its value if all worlds agree and with \undet{} otherwise; questions whose chain is absent from the context are
dropped. The three sizes contain 195, 199 and 192 questions, of which 36--45 per size are undetermined.
\textbf{MEME.} We use
the filler32k configuration with the official before- and after-change query points, scored as MEME v1.1, which
removes ten mislabeled absence probes (20 of the 1,188 questions of v1.0, counting both query points).

\begin{table*}[t]
\centering
\caption{Outcomes split by whether the evidence determines the answer, pooled over the three backbones and the two
harnesses (\% of the questions in each group; per backbone and harness, FC-PO has 462 answerable and 124 undetermined
questions, MEME 948 and 220). Abst.: an explicit abstention; None: no answer (the run ended without one). On
undetermined questions, abstaining is the correct outcome and any value is a wrong answer. The best right and
abstention rates and the lowest wrong-answer rates are in bold.}
\label{tab:breakdown}
\tabstyle
\begin{tabular*}{\textwidth}{@{\extracolsep{\fill}}l rrrr rrr rrrr rrr@{}}
\toprule
& \multicolumn{7}{c}{FC-PO} & \multicolumn{7}{c}{MEME} \\
\cmidrule(lr){2-8} \cmidrule(l){9-15}
& \multicolumn{4}{c}{Answerable} & \multicolumn{3}{c}{Undetermined} & \multicolumn{4}{c}{Answerable} & \multicolumn{3}{c}{Undetermined} \\
\cmidrule(lr){2-5} \cmidrule(lr){6-8} \cmidrule(lr){9-12} \cmidrule(l){13-15}
Method & Right & Wrong & Abst. & None & Abst. & Wrong & None & Right & Wrong & Abst. & None & Abst. & Wrong & None \\
\midrule
Full context & 55.8 & 19.2 & 3.8 & 21.3 & 38.0 & 37.2 & 24.7 & 81.8 & 15.7 & 1.8 & 0.7 & 27.3 & 71.4 & 1.3 \\
File + grep & 79.9 & 7.0 & 12.4 & 0.6 & 82.4 & 16.0 & 1.6 & 76.5 & 17.0 & 6.3 & 0.1 & 26.3 & 73.7 & 0.0 \\
BM25 & 86.9 & 5.7 & 7.0 & 0.5 & 82.8 & 16.4 & 0.8 & 74.3 & 20.0 & 5.0 & 0.7 & 25.2 & 74.8 & 0.1 \\
Mem0 & 53.9 & 15.6 & 29.0 & 1.6 & 69.0 & 27.7 & 3.4 & 75.5 & 19.4 & 4.7 & 0.5 & 11.7 & 88.3 & 0.0 \\
Valid-time overwrite & 63.7 & 21.9 & 9.9 & 4.6 & 18.7 & 74.2 & 7.1 & 76.2 & 19.1 & 4.6 & 0.0 & 44.3 & 55.7 & 0.0 \\
PRA & 52.5 & 18.3 & 14.9 & 14.3 & 23.7 & 57.7 & 18.7 & 48.9 & 28.8 & 14.4 & 7.8 & 8.9 & 90.5 & 0.7 \\
CoMMA & 63.6 & 14.5 & 16.3 & 5.6 & 36.2 & 53.9 & 9.9 & 57.4 & 30.3 & 9.7 & 2.6 & 5.4 & 94.4 & 0.2 \\
\textbf{CertMem (ours)} & \textbf{93.2} & \textbf{1.6} & 3.9 & 1.4 & \textbf{90.7} & \textbf{2.2} & 7.1 & \textbf{89.7} & \textbf{4.8} & 5.3 & 0.1 & \textbf{89.9} & \textbf{9.7} & 0.4 \\
\bottomrule
\end{tabular*}
\end{table*}

\section{Implementation Details}\label{app:setup}
\begin{figure*}[t]
  \centering
  \includegraphics[width=\textwidth]{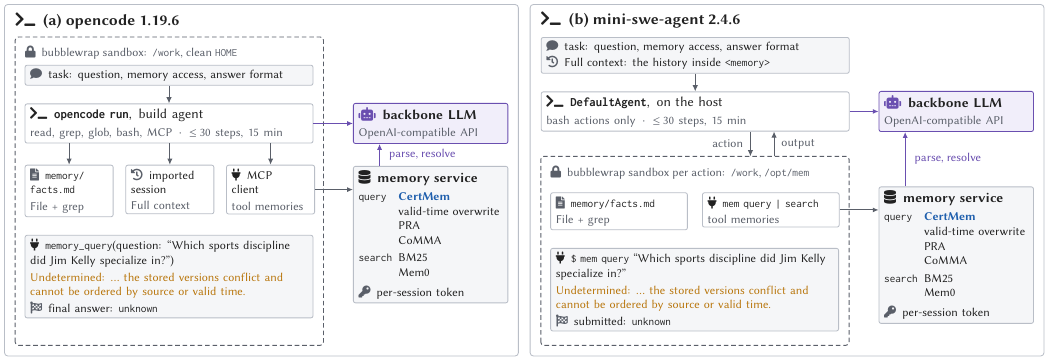}
  \caption{How each memory reaches the agent in the two harnesses. (a)~opencode runs entirely inside a bubblewrap
  sandbox that exposes only the session's working directory and a throw-away clean home directory; the full-context
  history is imported as the session's earlier conversation, and tool memories are remote MCP servers. (b)~mini-swe-agent
  runs its loop on the host and executes each bash action in a fresh sandbox that exposes the working directory and the
  \texttt{mem} command, which posts to the memory service over HTTP; the full-context history is placed in the task. In
  both, the memory service runs outside the sandbox and binds each session's token to one method and one memory, so an
  agent sees only its own method's tool and never another session's memory or a gold answer. \name{}, valid-time
  overwrite, PRA and CoMMA answer the question (\texttt{query}); BM25 and Mem0 return stored items (\texttt{search}). All
  LLM calls, the agent's and the memory's, use the same backbone. The trace is a recorded FC-PO session with GPT-6
  Luna, shortened.}
  \label{fig:harness}
\end{figure*}
\textbf{Harnesses.} opencode~1.19.6 runs non-interactively with a clean home directory and a remote MCP endpoint per
memory; mini-swe-agent~2.4.6 runs its default agent with a bash tool and a \texttt{mem} command
(Figure~\ref{fig:harness}). Every session runs in
a bubblewrap sandbox that exposes only its working directory, so no agent can read another session's memory or any
gold answer. \textbf{Full-context memory.} Following MemoryAgentBench, each chunk (or session) is wrapped in its
memorization template and placed in the agent's conversation before the question. \textbf{Extraction and parsing.}
\name{} uses one extraction call per session (per 2K characters for the synthetic streams) and one parsing call per question; prompts are given in the supplementary material. \textbf{Build cost.} Building a
memory is a one-time cost that Table~\ref{tab:main} does not count. On the five 64K FC-PO streams of
Figure~\ref{fig:scaling}(a) with GPT-6 Luna, \name{} spends 143 model calls and 0.41M tokens per memory, essentially one
extraction call per 2K characters, and valid-time overwrite reuses its facts. Mem0 spends 211 calls and 4.15M tokens,
ten times as many, because each \texttt{add} makes an extraction call and an update call that carries the related
memories already stored. The other methods make no model call before the questions: full context, the file and BM25
use the raw text, and PRA and CoMMA resolve conflicts while answering, which the token counts include (Table~\ref{tab:tokens}). Spread over the 199
questions of a 64K FC-PO memory, building adds about 2.1K tokens per question for \name{} and about 21K for Mem0,
against the 11K tokens that \name{} reads per question. \textbf{Token accounting.} The tokens of a question are those the backbone processes
while the agent answers it: the agent's prompts, both fresh and cached, its outputs and reasoning, and the model calls
that the memory itself makes while answering. Building the memory is counted separately, as above. \textbf{Decoding.} We follow each model card; DeepSeek V4.1
Flash uses temperature 1.0 and top-$p$ 0.95.

\section{Judge Validation}\label{app:judge}
The official judge of MEME is GPT-4o. We use Claude Haiku~5.5 with the official prompts, since it is
newer, inexpensive and from a provider that no evaluated backbone shares. On the 144 judgments with author
labels that MEME releases, Haiku~5.5 agrees on 140 ($\kappa = 0.931$), compared with 142 ($\kappa = 0.965$) for GPT-4o;
one of the four disagreements is a label contradicting MEME's deletion rule.

\section{Outcomes by Question Type}\label{app:breakdown}
Table~\ref{tab:breakdown} splits the outcomes of Table~\ref{tab:main} by whether the evidence determines the
answer. On answerable questions, \name{} answers the most and asserts the fewest wrong values on both benchmarks.
On undetermined questions, it asserts a value on 2.2\% of FC-PO's and 9.7\% of MEME's, whereas the methods that
consolidate or resolve conflicts into one value (Mem0, valid-time overwrite, PRA and CoMMA) assert one on
27.7--74.2\% and 55.7--94.4\%.

\section{Error Analysis}\label{app:errors}
We attribute every session of \name{} with GPT-6 Luna on FactConsolidation and FC-PO that is not answered correctly
(293 of 2,372 sessions over the two harnesses), step by step along the pipeline and against the generator's ground
truth. An error is a \emph{label} error when the context supports a different answer than the benchmark label, or none
(FactConsolidation only); an \emph{agent} error when a memory call returned the correct answer, or the agent never
called the memory, yet the final answer is wrong; an \emph{extraction} error when, under the gold query, some hop of
the gold chain holds a different set of possible values in the store than in the ground truth; a \emph{linking} error
when the store is right but an entity of the chain does not link to its stored subject; and a \emph{translation} error
when the store answers the gold query correctly but the plan parsed from the agent's call differs from it. Any other
error would come from the engine. Table~\ref{tab:errors} gives the counts. Label errors affect every method, so we
also rescore all methods on FactConsolidation against the answer that the context supports (582 of the 600
questions have one; it differs from the label on 48). Every method gains, and the comparison is unchanged:
\name{} is first with GPT-6 Luna (90.0 against 89.6 for valid-time overwrite) and within 1.9 points of the best
with the other two backbones, as with the original labels.

\begin{table}[t]
\centering
\caption{Errors of \name{} with GPT-6 Luna.}
\label{tab:errors}
\tabstyle
\begin{tabular*}{\columnwidth}{@{\extracolsep{\fill}}lrrr@{}}
\toprule
Source & FactConsolidation & FC-PO & Total \\
\midrule
Label not supported by the context & 129 & -- & 129 \\
Extraction & 52 & 43 & 95 \\
Query translation & 28 & 23 & 51 \\
Agent departs from the tool & 7 & 11 & 18 \\
Entity linking & 0 & 0 & 0 \\
Engine & 0 & 0 & 0 \\
\midrule
Total & 216 & 77 & 293 \\
\bottomrule
\end{tabular*}
\end{table}

\textbf{Examples.} \emph{Label:} for ``The continent where the country of citizenship of the spouse of the author of
\emph{American Pastoral} is related to is what?'', the latest facts of the 262K context lead to Antarctica, which \name{}
answers, while the label is Oceania. \emph{Extraction:} at 262K, neither ``Helen Vendler is employed by Harvard
University'' nor its later version with Yale University yields a fact, so the memory reports that nothing connects the
question to an answer. \emph{Agent:} asked for the city that hosts the headquarters of an institution, the memory
returns the label, 888 7th Avenue, three times; the agent judges that an address is not a city and answers New York
City from its own knowledge.

\end{document}